\documentclass[conference]{IEEEtran}
\usepackage{times}
\usepackage{amsmath,amssymb,amsthm}
\usepackage{algorithm}
\usepackage{graphicx}
\usepackage[noend]{algpseudocode}
\usepackage{booktabs}
\usepackage[numbers]{natbib}
\usepackage{multicol}
\usepackage[bookmarks=true]{hyperref}

\begin{document}

\title{PINE: Learning Humanoid State Estimation from Collocation Points under Physical Constraints}


%
\author{
\authorblockN{
Seokju Lee\authorrefmark{1},
Jeongtae Lee\authorrefmark{1},
Jeonghyeok Lim\authorrefmark{1},
Dongil Park\authorrefmark{2}\authorrefmark{3} and
Kyung-Soo Kim\authorrefmark{1}\authorrefmark{3}}
\authorblockA{
\authorrefmark{1}Mechatronics, Systems, and Control Lab\\
Korea Advanced Institute of Science and Technology (KAIST)\\
Email: \{dltjrwn0322, us03316, henricus0973, kyungsookim\}@kaist.ac.kr}
\authorblockA{
\authorrefmark{2}Korea Institute of Materials and Machinery (KIMM)\\
Email: parkstar@kimm.re.kr}
\authorblockA{
\authorrefmark{3}Corresponding authors}
}

\maketitle

\begin{abstract}
Estimating a humanoid robot's orientation, velocity, and position from proprioceptive measurements remains challenging due to accumulated inertial errors and changing contact conditions. Existing learning-based estimators generally require recorded motion data for training, even without ground-truth state supervision. To eliminate this dependency, we propose PINE (Physics-Informed Neural Estimation), a humanoid state estimation framework trained from physical constraints without motion trajectories. PINE generates independent collocation points from a robot model and learns state corrections by enforcing IMU kinematic consistency and physical contact constraints. During inference, PINE combines analytical IMU propagation with learned corrections to recursively estimate the robot's orientation, velocity, and position using only IMU and joint sensor measurements. On 26 real-world Unitree G1 recordings, PINE achieves a mean absolute trajectory error of 1.09 m and a rotation error of 3.6$^\circ$, reducing trajectory error by 49\% compared with the best-performing prior method. On three unseen simulation tasks, PINE achieves mean position and velocity errors of 0.083 m and 0.056 m/s, respectively, outperforming the evaluated baselines on both metrics. These results show that physics-informed learning can achieve accurate humanoid state estimation across diverse motions without recorded motion trajectories.
\end{abstract}

\IEEEpeerreviewmaketitle

\section{Introduction}
Accurate estimates of a robot's orientation, linear velocity, and position are essential for stable feedback control of humanoid robots~\cite{he2025hover}. In environments where external motion capture systems or visual sensors are unavailable, state estimation must rely solely on onboard proprioceptive sensors, such as inertial measurement units (IMUs) and joint sensors. However, IMU-based state estimation is susceptible to accumulated errors caused by sensor noise and biases, while the physical constraints available for estimation vary with the robot's contact conditions. These challenges become particularly pronounced during highly dynamic motions involving rapid orientation changes and frequent contact transitions~\cite{BaumgartnerM-RSS-26, HeT-RSS-25}. Moreover, during long-horizon operation, small estimation errors can accumulate and degrade position and orientation accuracy. Therefore, proprioceptive state estimation methods capable of maintaining accurate state estimates across diverse dynamic motions and extended operation horizons are needed.

\begin{figure}
    \centering
    \includegraphics[width=\linewidth]{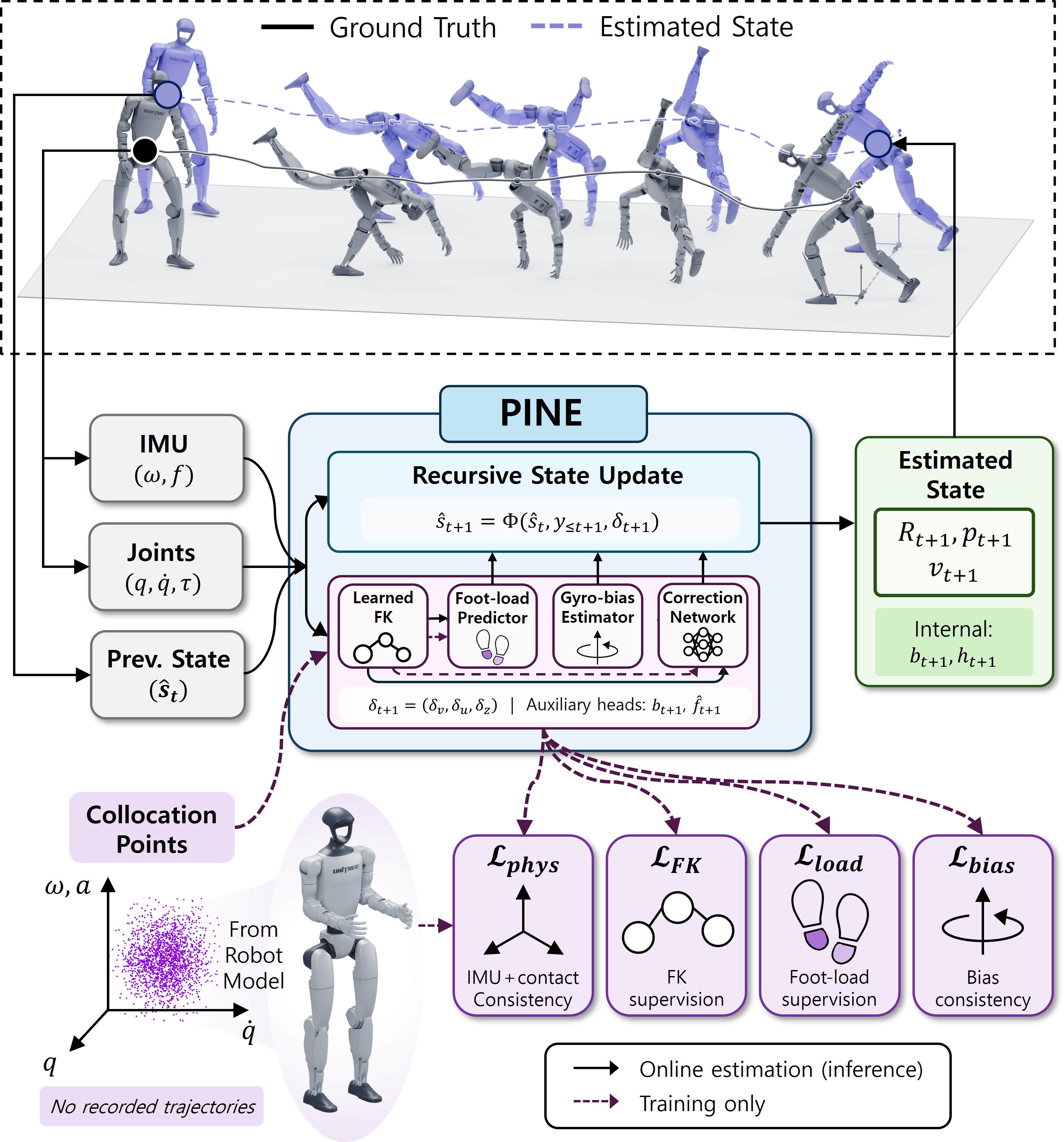}
    \caption{\textbf{PINE.} Trained without recorded motion trajectories, using only collocation points sampled from the robot model and physical constraints for state estimation. By combining closed-form IMU propagation with learned corrections, PINE enables recursive humanoid state estimation from proprioceptive measurements.}
    \label{fig:overview}
\end{figure}

Model-based approaches, including Extended Kalman Filters (EKFs)~\cite{hartley2020contact, wu2025doglegs} and smoothing-based optimization methods~\cite{kang2024fast, KangJ-RSS-26, wisth20129robust, yoon2023invariant}, have been widely investigated for state estimation in legged robots. These methods correct state estimation errors by combining IMU measurements with robot kinematics and contact constraints~\cite{kim2021legged}. However, the performance of contact-aided filters depends on accurate contact state estimation and the validity of stationary contact assumptions, while optimization-based methods incorporating complex physical constraints may require iterative computations. To address these limitations, hybrid approaches have been proposed to learn contact states, measurement uncertainties, or estimation errors using neural networks~\cite{BaumgartnerM-RSS-26, lee2026attention, pmlr-v164-lin22b}. Nevertheless, these approaches generally rely on motion data to train their neural network components.

Meanwhile, learning-based approaches have been investigated to directly estimate robot states from sensor measurements using neural networks~\cite{ji2022concurrent, yu2024state}. More recently, self-supervised methods that exploit the integration consistency of IMU measurement sequences without ground-truth states~\cite{qiu2026self}, as well as approaches that leverage large-scale motion datasets to handle diverse movements~\cite{chen2026unified}, have been proposed. Although these approaches reduce reliance on supervised learning or improve generalization across motions, they still require recorded or simulated sensor sequences or motion trajectories during training. We hypothesize that \emph{a state-correction function trained on independently sampled collocation points using physical constraints can provide accurate recursive estimates of a humanoid's base orientation, velocity, and position without trajectory-based training.}

To address these challenges, we propose \textbf{P}hysics-\textbf{I}nformed \textbf{N}eural \textbf{E}stimation (\textbf{PINE}), a humanoid state estimation framework trained using physical constraints without requiring motion datasets. As illustrated in Fig.~\ref{fig:overview}, PINE learns state correction functions from collocation points generated using the robot model and sensor specifications, rather than motion trajectories collected from simulation or physical robots. Specifically, the training objective combines physics-based residuals for IMU kinematics and contact consistency with model-derived losses for forward kinematics, foot-load prediction, and gyroscope-bias estimation. During inference, PINE combines closed-form IMU propagation with learned state corrections, integrating foot-load detection and gyroscope bias estimation into the recursive state update. This enables PINE to estimate the robot's orientation, velocity, and position using only IMU and joint measurements, without requiring motion trajectories or ground-truth states during training. We evaluate PINE across diverse simulated scenarios, including walking and acrobatic motions, publicly available long-horizon sensor recordings, and additional experiments conducted on a physical humanoid. The real-world experiments include long-horizon locomotion and highly dynamic motions to assess estimation accuracy and generalization to unseen motions. The main contributions of this work are summarized as follows:

\begin{itemize}
    \item We propose \textbf{PINE}, a physics-informed humanoid state estimator trained without trajectory datasets, using collocation points generated from a robot model and physical constraints.

    \item We develop a \textbf{recursive estimation framework} combining closed-form IMU propagation with learned corrections, without requiring a robot model or optimization during inference.

    \item We demonstrate \textbf{generalization to unseen motions and long-horizon estimation accuracy} through simulated acrobatic motions, public humanoid sensor recordings, and new physical robot experiments.
\end{itemize}

\section{Related Work}
Model-based state estimation for legged robots has evolved through Kalman filtering and optimization-based approaches. Hartley et al.~\cite{hartley2020contact} proposed the contact-aided Invariant Extended Kalman Filter (InEKF), which combines Lie group-based state representations with contact kinematic constraints. However, such methods rely on stationary contact assumptions and explicitly defined measurement models, which can lead to degraded estimation accuracy during foot slippage or abrupt contact transitions. Kang et al.~\cite{KangJ-RSS-26} introduced PRIME, which jointly optimizes state trajectories, contact forces, and inertial parameters using differentiable contact dynamics. Although this approach explicitly accounts for complex contact physics, iterative optimization increases computational cost.

Meanwhile, learning-based state estimation has evolved toward learning nonlinear relationships between sensor measurements and robot states using neural networks. Early approaches improved estimation performance through concurrent learning with locomotion policies or Transformer-based architectures~\cite{ji2022concurrent, yu2024state}, while recent studies have sought to reduce dependence on ground-truth supervision and specific motion distributions. Qiu et al.~\cite{qiu2026self} introduced SSIO, a self-supervised method that learns from IMU integration consistency without ground-truth states, while Chen et al.~\cite{chen2026unified} proposed UIE, which leverages human and retargeted humanoid motion data to improve generalization across diverse motions. Despite different learning strategies, these approaches rely on recorded sensor sequences or motion trajectories during training.

Another line of research combines model-based estimators with neural networks to improve specific components of the estimation process. Previous studies have enhanced Kalman filtering by learning contact states, measurements, or estimation errors~\cite{lee2026attention, pmlr-v164-lin22b, qiu2025airio, youm2025legged}. In particular, Baumgartner et al.~\cite{BaumgartnerM-RSS-26} introduced CoCo-InEKF, which learns continuous contact velocity covariances instead of binary contact states to handle complex contact conditions. These hybrid approaches combine physical models with learning, but their neural components rely on recorded motion data and supervision such as state errors or contact labels.

Meanwhile, Physics-Informed Neural Networks (PINNs)~\cite{raissi2019physics} incorporate residuals of physical equations into the training objective to reduce data dependency. This principle has also been applied to state estimation. Gambietz et al.~\cite{gambietz2026sspinnpose} proposed SSPINNpose, which estimates human lower-limb kinematics and kinetics from recorded IMU data without ground-truth kinematic labels by enforcing physical consistency with a human body model. However, this approach still relies on recorded sensor trajectories during training. In contrast, PINE learns state correction functions from independently generated collocation points and physical constraints derived from the robot model, enabling recursive humanoid state estimation without trajectory datasets.

\section{Physics-Informed Neural Estimation}
\label{sec:pine}
\subsection{Overview}
We propose Physics-Informed Neural Estimation (PINE), a framework for estimating humanoid robot states using only proprioceptive sensors. The estimated states consist of the base orientation $\mathbf{R}_t\in SO(3)$, position $\mathbf{p}_t\in\mathbb{R}^3$, and linear velocity $\mathbf{v}_t\in\mathbb{R}^3$ expressed in the body frame. At time $t$, the available proprioceptive measurements consist of angular velocity $\boldsymbol{\omega}_t$ and specific force $\mathbf{f}_t$ from the IMU, as well as joint measurements including positions $\mathbf{q}_t$, velocities $\dot{\mathbf{q}}_t$, and torques $\boldsymbol{\tau}_t$. PINE updates the robot state from the previous state estimate and current sensor measurements.

The core architecture of PINE combines analytical IMU propagation with neural state corrections. The network predicts state corrections from joint kinematics and contact-related information, which are incorporated into the coupled recursive update of orientation, velocity, and position. The overall estimation process is formulated as follows.
\begin{equation}
    \begin{aligned}
    \boldsymbol{\delta}_t
    &=F_\theta(
    \hat{\mathbf{s}}_{t-1},
    \bar{\mathbf{y}}_{t-1:t},
    \mathbf{k}_t),\\
    \hat{\mathbf{s}}_t
    &=\Phi(
    \hat{\mathbf{s}}_{t-1},
    \mathbf{y}_{\leq t},
    \boldsymbol{\delta}_t),
    \end{aligned}
    \label{eq:pine_overview}
\end{equation}
Here, $\mathbf{y}_t$ denotes proprioceptive measurements, $\bar{\mathbf{y}}_{t-1:t}$ denotes the bias-corrected sensor features, and $\mathbf{k}_t$ represents the learned kinematic features. The causal history $\mathbf{y}_{\leq t}$ includes the joint-displacement history required for gyroscope-bias estimation. The internal state $\hat{\mathbf{s}}_t$ includes orientation, position, velocity, gyroscope bias, and foot-height anchors.

PINE is trained without motion trajectories or ground-truth state labels by independently sampling previous-state and sensor configurations within specified physical ranges. The learning objective combines inertial and contact consistency with model-derived constraints for forward kinematics, foot loading, and gyroscope bias. During inference, PINE does not require an analytical robot model or iterative optimization.

\subsection{Inertial Propagation and Learned Corrections}
To construct kinematic features for state correction, a learned forward kinematics module computes the relative positions and velocities of foot sole points, whole-body contact candidates, and the center of mass from joint states and angular velocity. Point velocities are obtained by differentiating the learned position functions along joint velocities and incorporating the body rotational component. These kinematic features are provided to the correction network $F_\theta$, together with the previous state estimate and sensor measurements, to generate a correction vector $\boldsymbol{\delta}_t=[\boldsymbol{\delta}_{v,t}^\top,\boldsymbol{\delta}_{u,t}^\top,\delta_{z,t}]^\top$ for the recursive state update. To accommodate highly tilted configurations, the outputs of two correction experts are smoothly blended according to the previous tilt estimate.

Before inertial propagation, PINE recursively estimates the gyroscope bias. A separate network $G_\eta$ predicts a stationarity-support gate using IMU measurements, joint velocities, and causal joint-displacement features. The predicted gate controls the bias-update gain:
\begin{equation}
    \begin{aligned}
        \beta_t
        &=\operatorname{sigmoid}
        \left(G_\eta(\boldsymbol{\zeta}_t)\right),\\
        \mathbf{b}_t
        &=\mathbf{b}_{t-1}
        +\frac{\Delta t}{\tau_b}\beta_t
        (\boldsymbol{\omega}_t-\mathbf{b}_{t-1}),\\
        \tilde{\boldsymbol{\omega}}_t
        &=\boldsymbol{\omega}_t-\mathbf{b}_t,
    \end{aligned}
    \label{eq:bias_update}
\end{equation}
Here, $\boldsymbol{\zeta}_t$ denotes the causal sensor features and $\tau_b$ the bias-update
time constant. During stationary support, the measured angular velocity is used to update the bias estimate; during motion, the previous estimate is approximately maintained. The bias-corrected angular velocity is used consistently in learned kinematics, neural state correction, inertial propagation, and heading integration.

To represent the tilt component of the orientation $\mathbf{R}_t$, we define $\mathbf{u}_t=\mathbf{R}_t^\top\mathbf{e}_z$ as the world vertical direction expressed in the body frame, where $\mathbf{e}_z=[0,0,1]^\top$. We further define $\mathbf{a}_t=\Delta t\tilde{\boldsymbol{\omega}}_t/2$ and compute $\mathbf{f}_{b,t}$ by applying lever-arm compensation to the IMU-measured specific force to account for the sensor mounting offset. The tilt vector and linear velocity are propagated as follows:
\begin{equation}
    \begin{aligned}
    \mathbf{B}_t &=
    (\mathbf{I}+[\mathbf{a}_t]_\times)^{-1},\\
    \mathbf{A}_t &=
    \mathbf{B}_t(\mathbf{I}-[\mathbf{a}_t]_\times),\\
    \mathbf{u}_{g,t} &=
    \mathbf{A}_t\mathbf{u}_{t-1},\\
    \Delta\mathbf{u}_{g,t} &=
    \kappa_t c_t
    (\hat{\mathbf{f}}_{b,t}-c_t\mathbf{u}_{g,t}),\\
    \mathbf{u}_t &=
    \operatorname{normalize}\Big(
    \mathbf{u}_{g,t}
    +\Delta\mathbf{u}_{g,t}
    +\alpha_u\boldsymbol{\delta}_{u,t}
    \Big),\\
    \mathbf{v}_t &=
    \mathbf{A}_t\mathbf{v}_{t-1}
    +\alpha_v\boldsymbol{\delta}_{v,t}\\
    &\quad
    +\Delta t\,\mathbf{B}_t
    \Big(
    \mathbf{f}_{b,t}
    -\frac{g}{2}(\mathbf{u}_{t-1}+\mathbf{u}_t)
    \Big).
    \end{aligned}
    \label{eq:imu_propagation}
\end{equation} 
Here, $[\cdot]_\times$ denotes the skew-symmetric matrix operator, $\hat{\mathbf{f}}_{b,t}$ is the normalized specific force, and $c_t=\mathbf{u}_{g,t}^\top\hat{\mathbf{f}}_{b,t}$. The quasi-static correction gain $\kappa_t=\chi_t(\sigma_u/\sigma_g)^2/[1+\chi_t(\sigma_u/\sigma_g)^2]$ is modulated by $\chi_t=\exp[-((\|\mathbf{f}_{b,t}\|-g)/\sigma_f)^2
-(\|\tilde{\boldsymbol{\omega}}_t\|/\sigma_\omega)^2]$, determined by the specific-force magnitude and angular velocity. The coefficients $\alpha_u$ and $\alpha_v$ scale the neural corrections.

The full orientation is reconstructed by combining the updated tilt vector with the heading increment obtained from the bias-corrected angular velocity. The estimated orientation is used to transform the corrected body velocity into the world frame, which is integrated to update the three-dimensional position. Consequently, learned state corrections and gyroscope-bias estimation are incorporated into the full pose update.
\begin{equation}
    \begin{aligned}
    \mathbf{M}_t &=
    \operatorname{align}(\mathbf{u}_t,\mathbf{u}_{t-1}),\\
    \mathbf{R}_t &=
    \exp(\Delta\psi_t[\mathbf{e}_z]_\times)
    \mathbf{R}_{t-1}\mathbf{M}_t,\\
    \mathbf{p}_t^{\mathrm{pred}}
    &=\mathbf{p}_{t-1}
    +\frac{\Delta t}{2}
    \Big(\mathbf{R}_{t-1}\mathbf{v}_{t-1}\\
    &\qquad+\mathbf{R}_t\mathbf{v}_t\Big)
    +\alpha_z\delta_{z,t}\mathbf{e}_z.
    \end{aligned}
    \label{eq:pose_propagation}
\end{equation}
Here, $\operatorname{align}(\mathbf{u}_t,\mathbf{u}_{t-1})$ denotes the rotation aligning the current tilt with the previous tilt. The heading increment is obtained by removing the tilt rotation from the bias-corrected gyroscope rotation:
\begin{equation}
\begin{aligned}
(q_{w,t},\mathbf{q}_{v,t})
&=\operatorname{quat}\left(
\mathbf{M}_t^\top
\exp(\Delta t[\tilde{\boldsymbol{\omega}}_t]_\times)
\right),\\
\Delta\psi_t
&=2\operatorname{atan2}
\left(
\mathbf{q}_{v,t}^{\top}\mathbf{u}_t,
q_{w,t}
\right).
\end{aligned}
\label{eq:heading_increment}
\end{equation}

However, integrating vertical velocity can accumulate small estimation errors, resulting in height drift over long periods. To mitigate this, PINE maintains contact reference points for supporting feet using a learned foot-load predictor and corrects the vertical component of the predicted position. The load-bearing state of each foot is predicted from joint torques and kinematic features, and the lowest sole point among the feet satisfying the support conditions is selected as the reference. Let $h_{j,t}^{m}$ denote the relative height of foot $j$ and $h_{j,t-1}$ its previous contact reference height. The final height and position are then updated as follows:
\begin{equation}
    \begin{aligned}
    e_{j,t}
    &=h_{j,t}^{m}
    -(h_{j,t-1}-\Delta z_t),\\
    z_t
    &=z_t^{\mathrm{pred}}
    -\lambda_h
    \frac{\sum_j c_{j,t}e_{j,t}}
    {\max(1,\sum_j c_{j,t})},\\
    \mathbf{p}_t
    &=\mathbf{p}_t^{\mathrm{pred}}
    +(z_t-z_t^{\mathrm{pred}})\mathbf{e}_z.
    \end{aligned}
    \label{eq:contact_height}
\end{equation}
Here, $z_t^{\mathrm{pred}} =\mathbf{e}_z^\top\mathbf{p}_t^{\mathrm{pred}}$ and $\Delta z_t=z_t^{\mathrm{pred}}-z_{t-1}$. The indicator $c_{j,t}\in\{0,1\}$ is determined by the predicted foot load, a support gate, and the relative sole heights. The relative height anchor is updated as
\begin{equation}
    h_{j,t}=
    \begin{cases}
    h_{j,t-1}-(z_t-z_{t-1}), & c_{j,t}=1,\\
    h_{j,t}^{m}, & c_{j,t}=0.
    \end{cases}
    \label{eq:height_anchor_update}
\end{equation}
Height anchoring is restricted to foot contacts, whereas hand and knee contacts are considered in the whole-body contact-velocity constraint during training.

\subsection{Trajectory-Free Collocation Sampling}
PINE generates independent collocation points based on the robot model and sensor characteristics, without using recorded sensor sequences or simulation trajectories. For training the state correction network, each collocation point consists of a previous state estimate and two consecutive sensor measurements, with new samples generated at every training iteration. We define a state collocation point as
\begin{equation}
    \boldsymbol{\xi}^{(i)}
    =
    \left(
    \hat{\mathbf{s}}_{t-1}^{(i)},
    \mathbf{y}_{t-1:t}^{(i)}
    \right)
    \sim p_{\mathrm{col}}(\boldsymbol{\xi}).
    \label{eq:collocation_sampling}
\end{equation}
Here, $i$ denotes the sample index, and $p_{\mathrm{col}}$ is the sampling distribution defined over joint limits, sensor ranges, base states, and contact conditions. Joint positions, velocities, accelerations, IMU measurements, and previous states are generated within broad physical ranges without constructing temporally connected motion trajectories.

The state collocation distribution consists of 80\% contact-near samples and 20\% broad-range samples. Contact-near samples are constructed around base velocities consistent with stationary contact points, including physically consistent states and states perturbed by one-step inertial offsets or velocity deviations. The distribution covers double-foot, single-foot, and unloaded-foot conditions, as well as large body tilts and high angular rates. The center-of-mass specific force is sampled over 0.2--3$g$, while the contact-support gate is modulated by its projected vertical component.

Joint torques are not sampled as independent random variables but are computed using the robot's inverse dynamics and generated contact wrenches. Let $\boldsymbol{\nu}$ denote the generalized velocity and $\mathbf{W}_j$ the contact wrench. The joint torques are then computed as follows:
\begin{equation}
    \boldsymbol{\tau}
    =
    \mathbf{S}
    \left(
    \mathbf{M}(\mathbf{q})\dot{\boldsymbol{\nu}}
    +\mathbf{h}(\mathbf{q},\boldsymbol{\nu})
    -\sum_j\mathbf{J}_j^\top\mathbf{W}_j
    \right),
    \label{eq:collocation_torque}
\end{equation}
Here, $\mathbf{M}$ denotes the mass matrix, $\mathbf{h}$ represents the gravity and velocity-dependent terms, $\mathbf{J}_j$ is the contact Jacobian, and $\mathbf{S}$ is the actuated joint selection matrix. Contact wrenches are generated according to the selected support conditions and load distributions, while sensor noise and actuator saturation are incorporated into the computed torques. This preserves the physical relationship between joint torques and contact conditions in the training inputs.

A separate collocation distribution is used for gyroscope-bias estimation. Gyroscope biases and sensor noise are independently sampled under stationary, slow-motion, and dynamic conditions. Stationary samples enforce angular-rate consistency, while moving samples penalize unnecessary bias changes. Both collocation distributions are used within the same training procedure.

\subsection{Physics-Informed Training Objective}
PINE formulates its training objective based on physical relationships that the estimated states must satisfy, without relying on ground-truth state trajectories. At each collocation point, the network's predicted corrections are applied to compute the next state, and residuals associated with inertial kinematics and contact constraints are evaluated. Defining $\bar{\mathbf{u}}_t=(\mathbf{u}_{t-1}+\mathbf{u}_t)/2$ and $\bar{\mathbf{v}}_t=(\mathbf{v}_{t-1}+\mathbf{v}_t)/2$, the inertial kinematic residuals are expressed as follows:
\begin{equation}
\begin{aligned}
\mathbf{r}_{v,t}
&=\mathbf{v}_t-\mathbf{v}_{t-1}
-\Delta t\Big(
\mathbf{f}_{b,t}-g\bar{\mathbf{u}}_t
-\tilde{\boldsymbol{\omega}}_t
\times\bar{\mathbf{v}}_t
\Big),\\
\mathbf{r}_{u,t}
&=\mathbf{u}_t-\mathbf{u}_{t-1}
+\Delta t\,
\tilde{\boldsymbol{\omega}}_t
\times\bar{\mathbf{u}}_t,\\
r_{z,t}
&=z_t-z_{t-1}
-\frac{\Delta t}{2}
\Big(
\mathbf{u}_{t-1}^{\top}\mathbf{v}_{t-1}
+\mathbf{u}_t^{\top}\mathbf{v}_t
\Big).
\end{aligned}
\label{eq:inertial_residuals}
\end{equation}
The body-relative candidate velocities $\mathbf{V}_{k,t}$ are computed using the robot model during training. After excluding unloaded feet, higher weights are assigned to whole-body contact candidates with lower vertical positions. The contact weights and support gate are defined as follows:
\begin{equation}
\begin{aligned}
d_{k,t}
&=-(\mathbf{C}_{k,t}
-r_k\mathbf{u}_t)^\top\mathbf{u}_t,\\
w_{k,t}
&=\operatorname{softmax}_{k\in\mathcal{C}_t}
\left(\frac{d_{k,t}}{\epsilon_c}\right),\\
\gamma_t
&=\operatorname{clip}_{[0,1]}
\left(
\frac{\mathbf{f}_{\mathrm{com},t}^{\top}
\mathbf{u}_t/g-0.3}{0.2}
\right),
\end{aligned}
\label{eq:contact_selection}
\end{equation}
Here, $\mathbf{C}_{k,t}$ and $r_k$ denote the center and radius of contact candidate $k$, respectively, while $\epsilon_c$ controls the soft selection. The vector $\mathbf{f}_{\mathrm{com},t}$ denotes the center-of-mass specific force computed from the robot model.

In addition to the inertial residuals, we enforce consistency between the measured specific force and the gravity direction under quasi-static conditions. We also constrain the base velocity using the assumption that supporting contact points remain stationary in the world frame. The gravity and contact residuals are defined as follows:
\begin{equation}
\begin{aligned}
\mathbf{r}_{g,t}
&=\chi_t
\left(
\mathbf{u}_t\times\hat{\mathbf{f}}_{b,t}
\right),\\
\mathbf{r}_{c,t}
&=\mathbf{v}_t
+\sum_{k}w_{k,t}\mathbf{V}_{k,t},
\end{aligned}
\label{eq:gravity_contact_residuals}
\end{equation}

Each residual is normalized by a corresponding tolerance $\sigma_i$. The Huber loss $\rho_H$ is applied to the contact residual to limit the influence of large residuals caused by slipping or impacts. The overall physics-based loss is defined as follows:
\begin{equation}
\begin{aligned}
\mathcal{E}_{\mathrm{phys}}
=&\frac{\|\mathbf{r}_{v,t}\|^2}{\sigma_v^2}
+\frac{\|\mathbf{r}_{u,t}\|^2}{\sigma_u^2}
+\frac{r_{z,t}^2}{\sigma_z^2}\\
&+\frac{\|\mathbf{r}_{g,t}\|^2}{\sigma_g^2}
+\gamma_t
\rho_H\left(
\frac{\|\mathbf{r}_{c,t}\|^2}{\sigma_c^2}
\right).
\end{aligned}
\label{eq:physics_loss}
\end{equation}

In addition to the physics-based state loss, auxiliary losses are defined for forward kinematics, foot-load prediction, and gyroscope-bias estimation. The kinematic loss minimizes the discrepancy between learned kinematic features and model-derived positions and velocities. The foot-load prediction loss uses load-bearing indicators derived from torque-based contact-wrench estimation, while the gyroscope-bias loss enforces stationary angular-rate consistency and penalizes bias variation:
\begin{equation}
\begin{aligned}
\mathcal{E}_{\mathrm{FK}}
&=\sum_{m\in\mathcal{M}}\frac{1}{N_m}
\sum_{k\in\mathcal{K}_m}
\left(
\frac{\|\hat{\mathbf{P}}_{k,t}-\mathbf{P}_{k,t}\|^2}
{\sigma_P^2}
\right.\\
&\qquad\qquad\qquad
\left.+
\frac{\|\hat{\mathbf{V}}_{k,t}-\mathbf{V}_{k,t}\|^2}
{\sigma_V^2}
\right),\\
\mathcal{E}_{\mathrm{load}}
&=\sum_{j\in\{L,R\}}
\operatorname{BCE}(\pi_{j,t},y_{j,t}),\\
\mathcal{E}_{\mathrm{bias}}
&=\left(
\frac{s_t\|\boldsymbol{\omega}_t-\mathbf{b}_t\|^2}
{\sigma_{\mathrm{rest}}^2}
+
\frac{\|\mathbf{b}_t-\mathbf{b}_{t-1}\|^2}
{\sigma_{\mathrm{walk}}^2}
\right)\\
&\times
\left(
1+
\frac{\|\boldsymbol{\omega}_t-\mathbf{b}_{t-1}\|^2}
{\sigma_{\mathrm{rest}}^2}
\right)^{-1}.
\end{aligned}
\label{eq:auxiliary_losses}
\end{equation}
Here, $\mathcal{M}$ denotes the set of FK modules, and $\mathcal{K}_m$ contains the $N_m$ points associated with module $m$. The learned kinematic outputs $\hat{\mathbf{P}}_{k,t}$ and $\hat{\mathbf{V}}_{k,t}$ are compared with their model-derived counterparts $\mathbf{P}_{k,t}$ and $\mathbf{V}_{k,t}$. The predicted load probability is denoted by $\pi_{j,t}$, and $y_{j,t}$ is a binary indicator of whether the estimated vertical contact force exceeds or equals 40 N. Samples with saturated torques are excluded from the foot-load prediction loss. The indicator $s_t$ denotes sampled stationary conditions, and each $\sigma$ represents the corresponding residual tolerance.

The overall training objective combines the physics-based state loss with the three auxiliary losses. A robust transformation limits the influence of large physical residuals arising from inconsistent collocation points:
\begin{equation}
\begin{aligned}
\mathcal{L}
=&\;
\mathbb{E}_{\boldsymbol{\xi}\sim p_{\mathrm{col}}}
\Big[
\varphi(\mathcal{E}_{\mathrm{phys}})
+\mathcal{E}_{\mathrm{FK}}
+\mathcal{E}_{\mathrm{load}}
\Big]\\
&+
\mathbb{E}_{\boldsymbol{\zeta}\sim p_{\mathrm{bias}}}
\left[
\mathcal{E}_{\mathrm{bias}}
\right],\\
\varphi(x)
=&\;10\log(1+x/10).
\end{aligned}
\label{eq:total_training_loss}
\end{equation}
Here, $p_{\mathrm{col}}$ and $p_{\mathrm{bias}}$ denote the collocation distributions for state correction and gyroscope-bias estimation, respectively. This objective enables the estimator to learn from physical consistency and model-derived information without recorded motion trajectories.

\section{Experiments}
\label{sec:experiments}
\subsection{Experimental Setup}

We evaluate PINE on 26 real Unitree G1 recordings from SSIO datasets~\cite{qiu2026self} (63.9 min, 1.63 km) at 120 Hz, none of which are used for PINE training. All estimators start from the same initial reference state and subsequently use only their own estimates. LiDAR--inertial odometry provides the evaluation reference.

Learning-based baselines use recording-level five-fold cross-validation for \emph{Seen} and locomotion/dynamic motion-category splits for \emph{Unseen}, both evaluated on the same 26 recordings. The Unseen training splits contain unequal durations (49.8 and 16.8 min), confounding motion shift with training data volume. Model selection uses four separate development recordings and six simulation validation sets.

\begin{table}[t]
\centering
\caption{State estimation accuracy on real G1 recordings from SSIO~\cite{qiu2026self}.}
\label{tab:real_dataset}
\setlength{\tabcolsep}{2.1pt}
\renewcommand{\arraystretch}{0.94}
\footnotesize
\begin{tabular}{@{}lccc@{}}
\toprule
Method & ATE (m) & Vel. (m/s) & Rot. ($^\circ$) \\
\midrule
InEKF-kin & 10.66 & .535 & 53.5 \\
InEKF+SR & 7.07 & .255 & 41.2 \\
SET & 2.12/5.68 & .110/.221 & 6.8/6.1 \\
AirIO & 2.56/6.91 & .121/.247 & -- \\
AirIO$^\dagger$ & 3.05/6.51 & .123/.239 & -- \\
AirIO$^\dagger$+P & 2.43/4.04 & \textbf{.096}/.175 & -- \\
SSIO & 4.87/7.66 & .195/.290 & -- \\
SSIO+P & 3.21/6.36 & .165/.268 & -- \\
\midrule
\textbf{PINE (ours)} & \textbf{1.09}
& \textbf{.096} & \textbf{3.6} \\
\bottomrule
\end{tabular}
\parbox{\columnwidth}{
\vspace{3pt}\raggedright\scriptsize
Entries: Seen/Unseen. $\dagger$: AirIO without attitude input. --: no orientation estimate.}
\end{table}

\subsection{Results and Discussion}

On the 26 real G1 recordings, PINE achieves a mean ATE of 1.09 m, a velocity error of 0.096 m/s, and a rotation RMS error of $3.6^\circ$ (Table~\ref{tab:real_dataset}). Compared with SET, the best-performing prior method in the Seen setting, PINE reduces ATE by 49\% (2.12 to 1.09 m) and rotation error by 47\% ($6.8^\circ$ to $3.6^\circ$). Its velocity error also matches AirIO$^\dagger$+P to three decimal places.

When test motion categories are excluded from training, the ATE of SET and AirIO increases to 5.68 m and 6.91 m, respectively. In contrast, PINE maintains an ATE of 1.09 m on the same recordings without retraining, as its training does not depend on recorded motion trajectories. These results demonstrate the feasibility of accurate state estimation across real locomotion and dynamic motions without trajectory-based training.

Unlike velocity-only methods such as AirIO and SSIO, which use a shared AHRS for trajectory integration, PINE jointly estimates orientation, velocity, and position within a recursive framework. Its 1.09-m ATE and $3.6^\circ$ rotation error are therefore obtained using its own orientation estimates, without relying on a separate attitude estimator. This is particularly relevant for trajectory estimation, where orientation errors directly affect the integration of body velocity into world-frame position.

\clearpage
\bibliographystyle{plainnat}
\bibliography{references}
\end{document}